\documentclass[]{qyro_research}

\usepackage{times} 
\usepackage{amssymb}
\usepackage{xspace}
\usepackage{mathtools}
\usepackage{tabularx}
\usepackage{enumitem}
\usepackage{amsthm}
\usepackage{float}

\newcommand{\ww}{WindowWorld0}
\newcommand{\head}[1]{\par\vspace{4pt}\noindent\textbf{#1}\hspace{0.45em}\ignorespaces}
\newcommand{\flow}{$\pi_{0.5}$}
\newcommand{\rel}{\mathrm{rel}}
\newtheorem{observation}{Observation}

\hypersetup{pdftitle={WindowWorld0: The Interface Between Video Prediction and Robot Control},
  pdfauthor={Bingye Chen, Hao Dong, et al.},
  pdfsubject={Technical report},
  pdfkeywords={vision-language-action models; video world models; flow matching; bimanual manipulation; robot foundation models}}

\title{WindowWorld0: The Interface Between Video Prediction and Robot Control}

\author{QYRO Team}

\abstract{Video is the densest supervision available to a robot policy, but what a policy gains from it depends less on the objective than on the interface through which video and action meet. We present \ww, a robot foundation model that denoises, with one transformer, two future video latents per camera and a 32-step action chunk under a shared flow time. Three interface decisions organize the design. Each camera is encoded by its own pass through a shared frozen autoencoder, so a missing view contributes no tokens instead of padding. A ``2+2'' window holds 1.6\,s of visual context as four latents per view while state and action remain dense at the 30\,Hz control rate, which makes the model a closed-loop feedback law rather than an open-loop visual predictor: noising the state history raises rollout error $2.30\times$. Actions are end-effector poses relative to the current flange, supervised on the measured trajectory, which removes a source-dependent two-frame command lead by construction. Pretraining mixes 31 open video corpora (25.75\,TB, 281,524 episodes) one-to-one with about 7,000\,h of dual-arm teleoperation across 225.3\,M windows on 88 B300 GPUs. At the same interface, adding robot video helps far less than fixing the interface: the layout alone moves real-robot success from 39.7\% to 62.7\%, while robot pretraining adds 2.4 points on top of it. With per-task post-training \ww\ reaches 65.1\% mean success over seven tasks, against 56.6\% for \flow\ with 2,100\,h of in-domain pretraining; one multi-task checkpoint gives up 1.6 points. Open-loop error over 32 steps is 17.5\,mm, 54\% of holding the pose, and its advantage grows with motion while static windows drift by about 5\,mm. We report these findings together with the failure modes that remain: warmup-edge optimizer instability localized to the action head, static drift, and long-horizon sorting on which every method stays at or below 26\%.}

\begin{document}
\maketitle

\section{Introduction}

Two signals are available to a manipulation policy: what the robot does, which is cheap and exactly labelled, and what the world looks like, which is dense but unlabelled. Teleoperated data that carries both is scarce and narrow; video of people and robots handling objects is abundant and carries no actions. A natural response is to train one network on both, and a large literature now does so by adding a video or world-model objective to an action model \cite{black2024pi0,intelligence2025pi05,du2023unipi,bruce2024genie}. The open question is not whether the objective helps but \emph{where} it helps, and which decisions determine whether the help survives the trip from pretraining to a physical robot.

This paper reports what we measured while building \ww, a bimanual robot foundation model whose single transformer predicts future video latents and future actions together. We trained five full-scale versions, each changing as little as possible, and evaluated the final one on a real dual-arm robot across seven tasks. The results point away from the objective and toward the interface. Video and action gradients in the shared trunk are nearly orthogonal (median cosine $0.003$ over the final run), so the two objectives do not cooperate by pointing the same way. What they share is the token sequence: how cameras become tokens, how much time a window contains, and which signal the actions are compared against. Those three choices, not the loss weight or the amount of video, accounted for most of the difference between a model that reaches 39.7\% success and one that reaches 65.1\%.

\begin{figure}[!t]
\centering
\includegraphics[width=\textwidth]{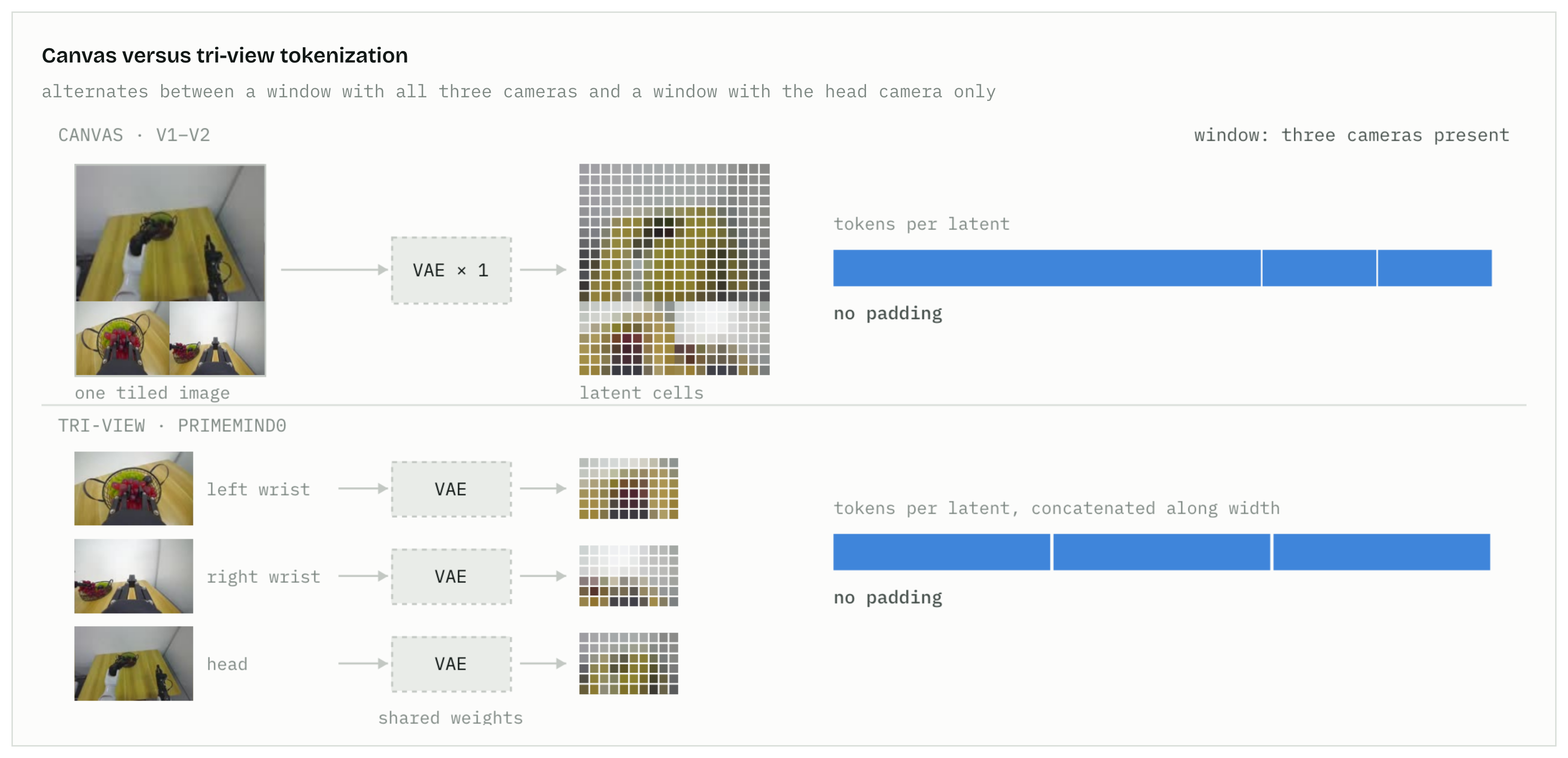}
\caption{\textbf{Token interface.} A tiled canvas encodes absent views as grey padding that is attended to and supervised (18.7\% of video tokens; 35\% of a head-only window). Tri-view encodes each camera with shared frozen weights and concatenates latents along width; an absent view contributes nothing. Right: measured consequences of the layout at 200 steps, four GPUs, under native and video-pretrained initialization. The layout effect is about ten times seed-to-seed noise.}
\label{fig:tokenize}
\end{figure}

\head{Three interfaces}
\begin{enumerate}
\item \emph{Token interface.} The robot has three cameras; open video has one or two; recordings differ in which are present. Tiling every view into one canvas forces absent views to become grey pixels that are encoded, attended to, and counted in the loss: 18.7\% of all video tokens in our first design, and 35\% of the canvas for a head-only window. \ww\ instead encodes each camera separately with shared frozen weights and concatenates the latent grids along width. No padding tokens, no cross-camera receptive field, 21\% faster steps and 19.9\,GB less memory per GPU (Fig.~\ref{fig:tokenize}).
\item \emph{Time interface.} Video latents are expensive and proprioception is nearly free. A symmetric window wastes the second and starves the first. The 2+2 window spends its budget where each signal needs it: four latents per view spanning 1.6\,s, 17 measured states in, and 32 actions out at the full control rate. Conditioning on dense state is what turns a predictor into a controller; replacing the state history with noise multiplies rollout error by $2.30$ (Fig.~\ref{fig:window}).
\item \emph{Reference interface.} In one production fleet the commanded joint signal leads the measured state by 2.1 frames; in another corpus it does not. A model trained on both receives inconsistent timing, and no amount of data fixes it. From V4 on, actions and state are both measured, expressed relative to the current flange frame, with 6-D rotations and absolute grippers. The offset disappears by construction and the numeric range of translation targets halves (Fig.~\ref{fig:frame}).
\end{enumerate}

\head{What the interface buys, and what it does not}
The clearest evidence is a controlled comparison on real hardware. The same V1 video-only checkpoint, post-trained on the same task data, reaches 39.7\% with the canvas layout and 62.7\% with tri-view: one interface change, 23 points. Robot pretraining at fixed layout adds 2.4 points on average, and unevenly: $+16$ points on erasing, 0/36 to 17\% on sorting, and $-13.5$ points on two fruit tasks. The video prior plus a well-designed interface does most of the work; in-domain action data buys task-specific competence where the scene is ambiguous.

\head{Contributions}
\begin{itemize}
\item \textbf{A model and a recipe.} \ww\ trains stably for 20,000 steps on a one-to-one mixture of 31 open video corpora and about 7,000\,h of dual-arm teleoperation, 225.3\,M windows on 88 B300 GPUs, at 46.9\,ms per window.
\item \textbf{Three interface decisions with measurements.} Tri-view tokenization, the dense-in/dense-out 2+2 window, and relative measured targets, each isolated in a controlled comparison and each traceable to a real-robot outcome.
\item \textbf{What transfers.} Layout transfers strongly and robot pretraining transfers selectively; a single multi-task checkpoint costs 1.6 points; sorting stays at or below 26\% for every method, which locates the open problem in long-horizon composition rather than perception.
\item \textbf{Two failure modes analysed rather than hidden.} Loss spikes at the end of warmup are an optimizer-state phenomenon localized to the action output layer (relative step size $35\times$ the backbone), not a data phenomenon; static windows drift by 5.2\,mm where holding the pose errs by 0.6\,mm, which we trace to the absence of a stationarity prior.
\end{itemize}

\section{Related Work}

\head{Vision-language-action models}
A line of work turns a pretrained vision-language model into a policy by attaching an action head \cite{brohan2023rt2,kim2024openvla,octo2024octo}. \flow\ and its predecessor \cite{black2024pi0} replace the head with a flow-matching action expert and train on heterogeneous robot data; FAST tokenization trades continuous regression for discrete action tokens \cite{pertsch2025fast}. These models supervise action only. Our question is what changes when the same trunk must also explain the visual future, and our answer is that the interface dominates.

\head{Video world models for control}
Video generators have been used as planners \cite{du2023unipi}, as simulators \cite{bruce2024genie,yang2024ivideogpt}, and as representation learners for policies \cite{hafner2025dreamer,cheang2024gr2}. Most such systems predict video and then act through a separate inverse-dynamics step, or learn a latent world model whose rollout is the policy's input. \ww\ differs in that both quantities are targets of the same denoiser at the same flow time, so every denoising step refines the visual forecast and the action chunk together; the model never rolls out a video to act.

\head{Data at scale}
Open X-Embodiment \cite{oneill2024oxe} and DROID \cite{khazatsky2024droid} established cross-embodiment robot corpora; egocentric human video \cite{grauman2022ego4d,damen2022epic} and large robot collections \cite{agibot2025} supply visual diversity without compatible actions. Our mixture uses 31 such corpora with square-root temperature sampling and reports, unusually, that source identity explains 65\% of the variance in per-episode video loss but predicts nothing about which episodes are visually degenerate.

\head{Timing and action parameterization}
The gap between commanded and measured joint signals is a known nuisance in fleet data; ACT-style chunking \cite{zhao2023act} and relative action representations are standard remedies. We quantify the offset per source (2.1 frames in one fleet, $\approx 0$ in another) and show that expressing actions relative to the measured flange removes it without a timestamp model.

\section{The Interface Problem}
\label{sec:problem}

Let a training window be
\begin{equation}
w=\bigl(I_{t-16:t},\ \ell,\ s_{t-16:t},\ a_{t+1:t+32}\bigr),
\end{equation}
that is, three camera streams, an instruction, 17 measured states and 32 future actions at 30\,Hz. A video--action model defines a token map $\mathcal{T}$, a temporal window $\mathcal{W}$, and a target map $\mathcal{R}$ for actions. The claim of this paper is that the behaviour of the trained system is governed mainly by $(\mathcal{T},\mathcal{W},\mathcal{R})$, and only secondarily by the loss weights that combine the two objectives.

This is not the usual framing. A video auxiliary loss is normally justified by gradient sharing: the visual objective shapes features that the action head then reads. That justification predicts that increasing the video weight, or the video data, should improve action accuracy smoothly. We observe neither. At $\lambda=50$ the action term is about 8\% of the loss but produces 5--10$\times$ the gradient norm of the video term, and the two gradients are almost orthogonal in the shared blocks (median cosine $0.003$ across the final run). The objectives coexist in one network without pulling it in one direction. What they genuinely share is the sequence: a token that exists because a camera was present, a time step that is dense because the controller needed it, a displacement measured from a frame that exists at inference.

\begin{observation}
The useful product of joint video--action training is a \emph{shared token sequence with a task-appropriate time base}, not a shared gradient direction. Design effort should go to the sequence, and $\lambda$ should be set at the plateau where action error stops improving, not where the two losses look balanced.
\end{observation}

The rest of the paper instantiates this claim: Section~\ref{sec:model} defines the three maps; Sections~\ref{sec:data}--\ref{sec:infra} describe the mixture and the machinery that made a 20,000-step run reproducible; Section~\ref{sec:exp} measures each interface decision and the resulting robot behaviour.
\section{Model}

\begin{figure}[t]
\centering
\includegraphics[width=\textwidth]{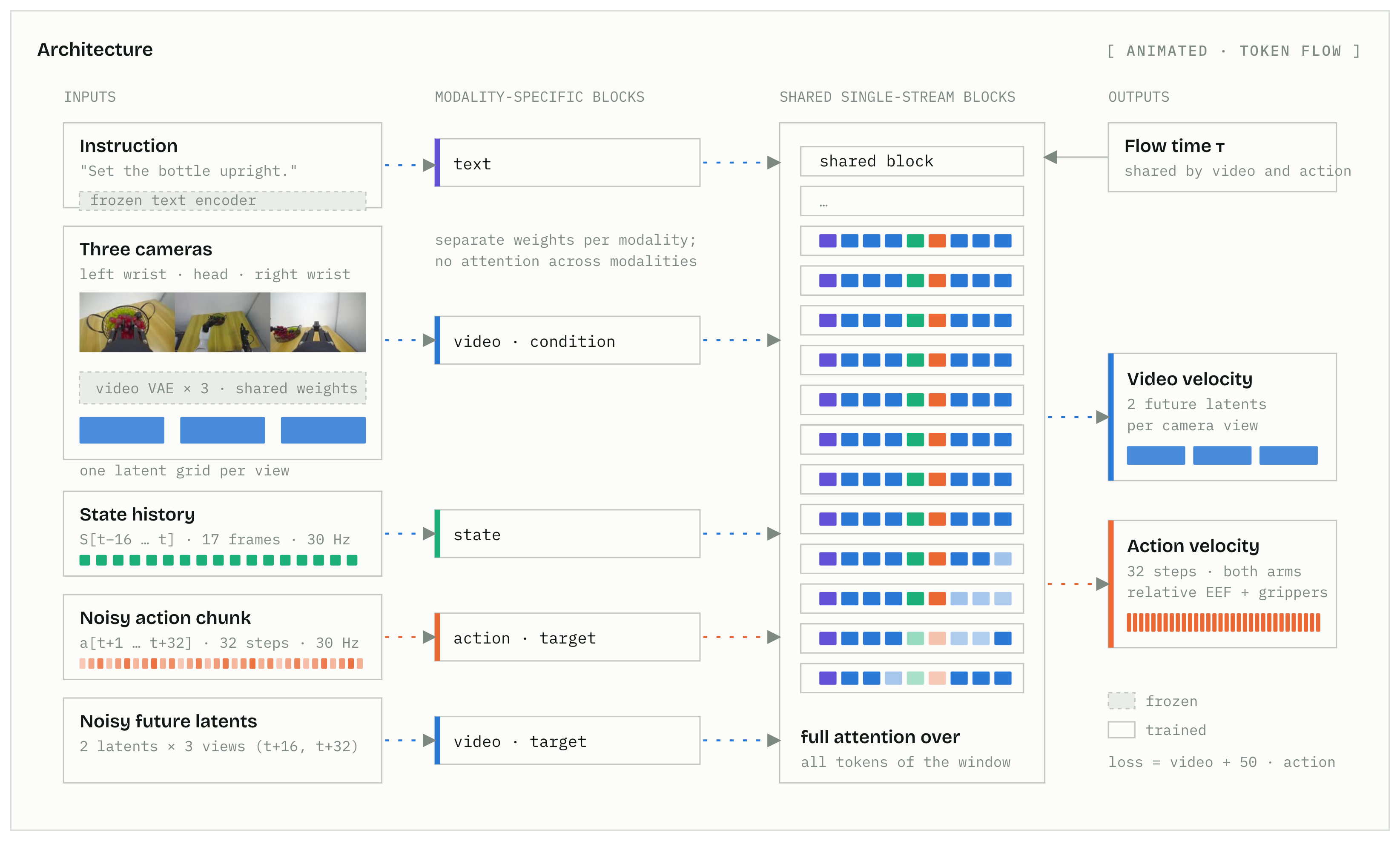}
\caption{\textbf{One sequence, three time scales.} Each camera passes through the same frozen
video autoencoder with its own camera index; the three latent grids are concatenated along width,
so an absent view produces no tokens. Text, 17 measured states, four video latents per view and the
noised action chunk form a single token sequence for a shared transformer. Two heads regress
flow-matching velocities at one shared time $\tau$: two future latents per view, and 32 end-effector
poses (relative, with 6-D rotation and absolute gripper) for both arms. Open-video windows carry a
zeroed state and no action loss. Widths and depths are omitted.}
\label{fig:arch}
\end{figure}
\label{sec:model}

\ww\ is a multimodal diffusion transformer trained with flow matching \cite{lipman2023flow}. Every input and output is a token in one sequence; the network has modality-specific input and output projections and a shared trunk with full self-attention.

\subsection{What the model sees and emits}
At inference the robot supplies a language instruction, a head camera and two wrist cameras, and the last 17 measured states at 30\,Hz. The model emits the next 32 actions for both arms. Actions are end-effector poses relative to the current flange, encoded as three translations, a 6-D rotation, and an absolute gripper opening per arm (20 numbers), so the chunk is a $32\times20$ matrix and its first row is zero by construction. The wrist views resolve contact and grasp geometry; the head view supplies scene layout. During pretraining the state is a 24-dimensional vector of joint positions, gripper readings and base signals; post-training re-learns input and output projections for the 24-state, 27-action joint-space interface of the target robot while keeping the trunk.

\subsection{Tri-view tokenization}
Our first two versions tiled the available cameras into one canvas and encoded it once. Missing cameras had to be filled with grey. Weighted by window, 18.7\% of video tokens were padding, and a window with only the head camera left 35\% of the canvas empty --- yet all of it entered the loss. The autoencoder's receptive field also mixed colour and texture across neighbouring cameras, so a wrist view could import statistics from the head.

\ww\ runs the autoencoder three times, once per camera, with shared frozen weights, and concatenates the latent grids along width in a fixed order: left wrist, right wrist, head. A camera that is absent produces no tokens, and a rotary camera index keeps the views distinguishable. The map from a variable number of views to a token set is therefore parameter-free: adding or losing a camera changes the sequence length, not the weights.

We compared five layouts under three initializations on four GPUs for 200 steps each. The best tri-view layout, concatenation along width, was faster (9.1--9.5\,s per step against a canvas baseline), used 19.9\,GB less peak memory per GPU, and gave lower held-out action error under both native and video-pretrained initialization; video quality was unchanged (PSNR above the VAE ceiling 6.82\,dB against 6.80\,dB). The layout effect was about ten times seed-to-seed noise. Canvas won in one setting only: when initialized from a checkpoint that had itself been trained on canvases, the fine-tuning loss was 0.0110 against 0.0120 --- an initialization effect, not a property of the layout. Distinguishing cameras only through the camera index, without spatial concatenation, was worst under every initialization, with action error 12--75\% higher.

\subsection{The dense-in, dense-out 2+2 window}
\label{sec:window}
\begin{figure}[!t]
\centering
\includegraphics[width=\textwidth]{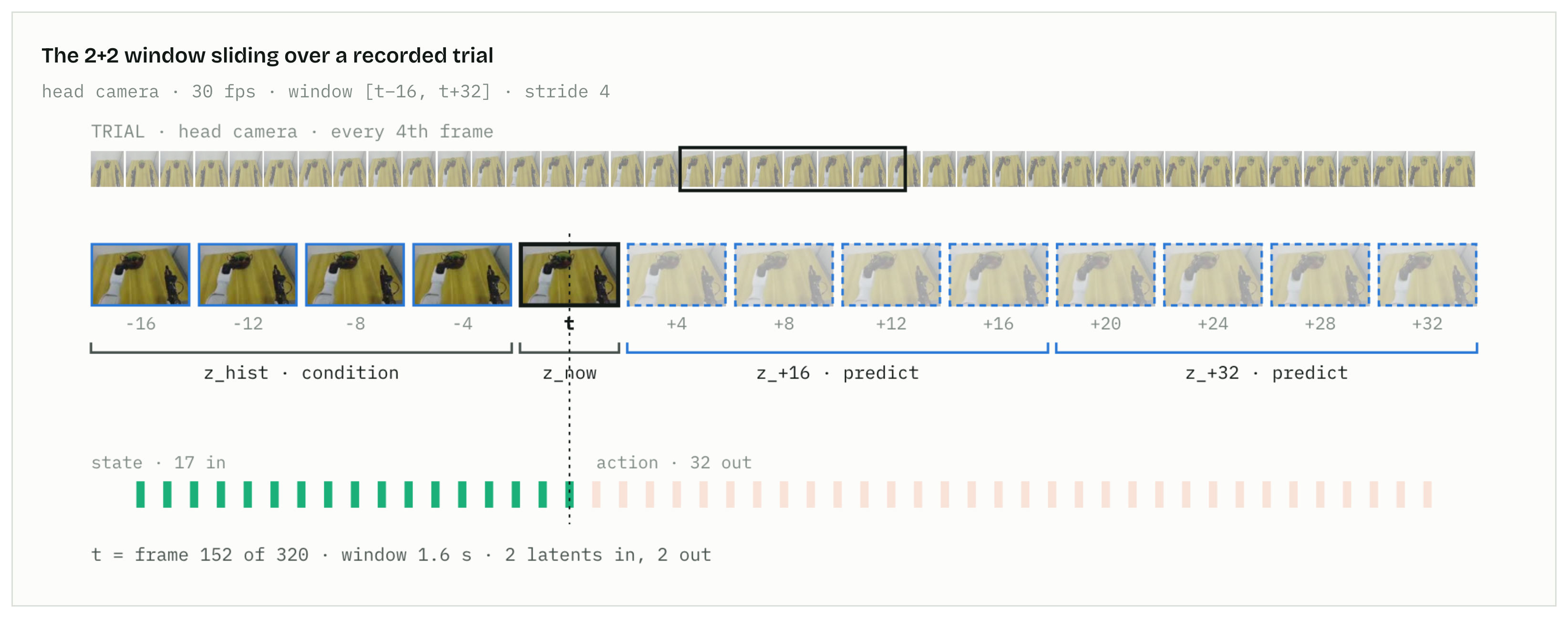}
\caption{\textbf{Time interface.} A window is sampled at $[t-16,\,t+32]$ frames. Thirteen frames at stride 4 become four latents per camera: the first five (history and current) supply two conditioning latents, the eight future frames supply two predicted latents at $t{+}16$ and $t{+}32$. State enters as 17 consecutive measurements and the target as 32 consecutive poses, both at 30\,Hz. The autoencoder accepts clips of at least nine frames, so each segment is padded to nine and only the needed latents are kept; per-frame perturbation tests confirmed that padding does not change the kept latents and that no future frame leaks into a conditioning latent.}
\label{fig:window}
\end{figure}

The training window decides what the model can learn about time. Video is expensive because every latent is a grid of tokens per camera; proprioception and actions are cheap, one token per time step. \ww\ treats them differently: it samples video sparsely and encodes it compactly, and keeps state and actions at the full 30\,Hz control rate. We call the result the 2+2 window: two conditioning latents and two predicted latents, with a dense state history in and a dense action chunk out (Fig.~\ref{fig:window}).

The four sparse latents cover 1.6\,s of visual dynamics, enough to see a grasp form or a bottle rotate. The 32 dense action steps cover the same horizon at the rate the controller runs. A prototype trained on a 498-episode subset compared this window with the default video profile: $1.79\times$ throughput at 47\% lower peak memory, and $24\%$ lower rollout joint error (0.0383\,rad over 25 episodes), reaching 153.6 windows/s.

Because the dense signals are cheap, the window is asymmetric in a way that matters for control. Replacing the state history with noise at evaluation raises rollout error $2.30\times$: the model is not a video predictor that happens to emit actions, it is a feedback law that reads the present. This shaped the co-training rule. Open-source video has no state and no compatible action, so its state is zeroed and its action loss is masked; otherwise the model would learn that state is uninformative precisely when the visual signal is strong.

Two boundary details matter in deployment. With edge padding, every frame of a valid segment can be a window centre and out-of-range reads are clamped to the first or last frame. The leading padding matches how inference starts cold, with the first observation repeated; the trailing padding stays in the loss, so the model learns that motion stops when a task ends. Edge padding increased the number of legal robot windows by 2.7\%, to 718 million. Building it also exposed an inference bug: the online observation buffer sampled history one frame later than training did. We fixed it before any real-robot evaluation.

\subsection{Relative, measured action targets}
\label{sec:frame}
V2 and V3 predicted absolute end-effector poses in the arm-base frame and used commanded joint positions as targets, passed through forward kinematics. Alignment analysis showed that in the production fleet the commanded signal leads the measured state by about 2.1 frames, while another data source records essentially no lead. A model trained on both receives inconsistent timing, and the inconsistency is invisible in any single-source loss curve: it appears as an irreducible error on fast motions.

\begin{figure}[!t]
\centering
\includegraphics[width=\textwidth]{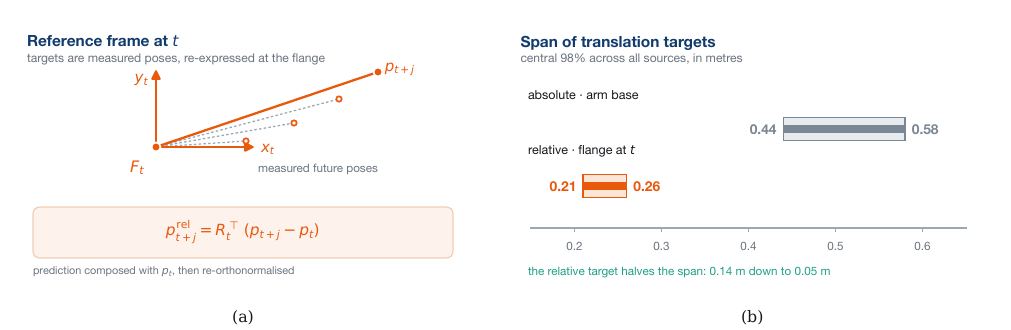}
\caption{\textbf{Reference interface.} Targets are expressed in the flange frame at $t$, on the measured trajectory. The transform removes the per-source command lead and halves the span of translation targets. At inference the prediction is de-normalized, composed with the current pose, and re-orthonormalized by Gram--Schmidt.}
\label{fig:frame}
\end{figure}

From V4 on, \ww\ expresses every pose relative to the current flange frame and takes state and action from the same measured sequence:
\begin{equation}
T_{\rel}(j)=T_t^{-1}T_j,\quad
p_{\rel}=R_t^{\top}(p_j-p_t),\quad
R_{\rel}=R_t^{\top}R_j,
\label{eq:rel}
\end{equation}
with the action chunk $\{T_{\rel}(t{+}1),\dots,T_{\rel}(t{+}32)\}$ for both arms. Rotation uses a 6-D representation and gripper openings stay absolute. The state history uses the same transform, so the current state is always the identity and the model predicts a displacement field anchored at the present. Because targets come from the measured trajectory, the command--measurement offset is absent by construction rather than estimated. The relative frame also halves the numeric range: the q01--q99 span of translation targets falls from 0.44--0.58\,m to 0.21--0.26\,m (Fig.~\ref{fig:frame}), so one action weight has comparable meaning across sources.

At inference the prediction is de-normalized and composed with the current pose, $T_t\cdot T_{\rel}$, and the rotation is re-orthonormalized with Gram--Schmidt. A consequence is that ``hold the current pose'' is a strong baseline for this parameterization: the zero action is literally the identity, and the model must learn to predict it, which it does not do perfectly (Section~\ref{sec:openloop}).

\subsection{Objective and sampling}
Video latents $x_0^v$ and actions $x_0^a$ are noised with one shared time $\tau$,
\begin{equation}
x_\tau=\tau\,\varepsilon+(1-\tau)\,x_0,
\label{eq:noise}
\end{equation}
\begin{equation}
\mathcal{L}=\frac{\sum_{\text{video}}\|\hat v-v\|^{2}+\lambda\sum_{\text{action}}\|\hat v-v\|^{2}}{N_{\text{video}}+N_{\text{action}}},
\label{eq:loss}
\end{equation}
where the network regresses the velocity $\varepsilon-x_0$ at every target token and $\lambda$ weights the action term. Training times $\tau$ are drawn from a logistic-normal distribution with a rational shift that concentrates mass near pure noise \cite{esser2024rectified}; the measured median is 0.977. Sampling uses 10 Euler steps on a shifted schedule (shift 5, no guidance). Because video and action share $\tau$, every denoising step refines the visual forecast and the action chunk together; there is no separate inverse-dynamics stage.

The 2+2 window contains fewer video tokens than a standard video window, which raises the effective action weight roughly fourfold. We therefore recalibrated $\lambda$ by sweeping 1 to 1000 on a short run. Action error falls steeply up to $\lambda=50$ and then plateaus: for $\lambda$ from 100 to 1000, action error stays within $-3\%$ to $+7\%$ of $\lambda=50$, while the cost in video quality keeps growing. The $\lambda=50$ gain over $\lambda=10$ reproduced with a second seed ($-19\%$ to $-21\%$). This plateau, not loss parity, is the right operating point.

\section{Data}
\label{sec:data}

\ww\ draws on two pools that differ in what they label. Open-source video provides visual diversity: egocentric human activity, tabletop robots, and grippers held by people. It has no compatible action space. Teleoperated dual-arm data provides the action labels for our robot.

\subsection{Open-source video: 31 corpora, temperature-sampled}
We converted 31 public datasets to one schema and decoded every frame of 1,860,842 candidate episodes with the same reader used in training. Only 1,726 episodes (0.093\%) failed; all failures were timestamp-precision faults, and no episode had missing or corrupt frames. Sources are sampled in proportion to the square root of their number of legal centre frames, which keeps the largest corpora from dominating while preserving their scale advantage. Within a 25.75\,TB budget the plan selected 281,524 episodes. Over the 143\,M windows of the video-only run, the realized share of every source was within 0.035 percentage points of plan, so the sampler introduces no drift between plan and execution.

\begin{figure}[!t]
\centering
\includegraphics[width=\textwidth]{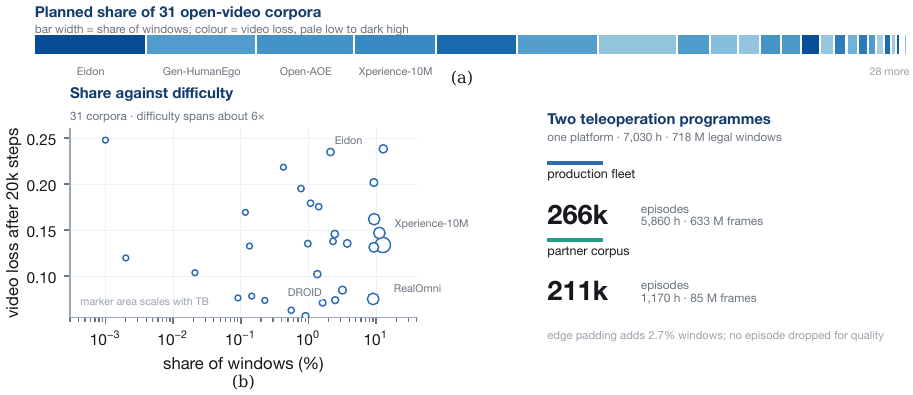}
\caption{\textbf{Data mixture.} Top: planned share of the 31 open video corpora, coloured by final video loss after 20,000 steps. Left: share against difficulty, marker area proportional to TB. The four largest corpora account for 45.9\% of windows; difficulty varies about sixfold and shows no clear relation to share, and source identity explains 65\% of the variance in per-episode loss ($\eta^2=0.646$), so source is a better predictor of loss than any per-episode statistic we tried. Right: the two teleoperation programmes; 718\,M legal windows after filtering and edge padding.}
\label{fig:data}
\end{figure}

Two properties of this pool are worth stating because they contradict common practice. First, difficulty is a property of the source, not of individual episodes: within a source, ranking by high training loss did not reliably identify black or frozen frames (AUC 0.498 on one large robot corpus), with motion magnitude the dominant confound. Loss is therefore a cheap first filter, and degenerate footage needs dedicated visual checks. Second, composition and difficulty are uncorrelated (Fig.~\ref{fig:data}), so a square-root sampler does not bias the mixture toward or away from hard domains.

\subsection{Dual-arm teleoperation}
Robot data comes from two collection programmes on the same platform. The first is a production teleoperation fleet operating at several sites: about 266,000 episodes, 5,860\,h and 633 million frames. The second is a partner-collected corpus with about 211,000 episodes and 1,170\,h. The two use different gripper hardware, so each has its own kinematic model, and flange poses are always computed from measured joints through forward kinematics. Windows in which the mobile base moves are replaced with other windows, because base motion breaks the flange-frame assumption of Eq.~\eqref{eq:rel}. After filtering and edge padding there are 718 million legal robot windows.

\subsection{What one batch contains}
Every GPU draws 64 open-video and 64 robot windows per step; across 88 GPUs that is 11,264 windows. Robot shares are counted over the 112.6 million robot windows actually trained. Open-source windows carry a video loss only, with zeroed state; robot windows carry both losses. Over 20,000 steps the run consumed 225.3 million windows, 15.7\% of the legal robot windows --- pretraining is nowhere near an epoch over the action-labelled pool, which is why the data mixture, and not repetition, sets the effective prior.

\section{Training}
\label{sec:training}

\subsection{Five versions, one question each}
Each version changed as little as possible and answered one question. V3, V4 and V5 all restart from the same native initialization, so their differences come from targets and data rather than from inherited weights.

\head{V1 --- video only.} Can open video build a usable world model? 31 corpora, tiled canvas, 20,000 steps on 88 B300 GPUs. All sources improved; loss 0.261 to 0.149. Outcome: a video backbone, and the exposure of padding and slow steps.

\head{V2 --- absolute end-effector poses.} Can the video backbone learn bimanual actions? Robot data only, from V1, absolute poses, $\lambda=10$. Action loss 1.45 to 0.0102 with diminishing returns. Outcome: it works, but every design choice around it is now suspect.

\head{V3 --- 1:1 co-training.} Is 1:1 co-training with tri-view stable at scale? Tri-view, $\lambda=50$, absolute targets from commands. Three times better than holding the pose. Outcome: relative, measured targets, after finding the two-frame command lead.

\head{V4 --- relative targets, robot only.} How far do relative measured targets go alone? Robot data only, lower head learning rate, one transient spike, action loss 0.0080 at 9,000 steps. Outcome: restore video co-training.

\head{V5 --- WindowWorld0.} Does relative co-training run 20,000 steps and beat V4? 1:1 mixture, edge padding, optimized kernels, cooldown. Action loss 0.00688, 4--28\% below V4 at matched robot exposure. Outcome: the released checkpoint.

\subsection{Final recipe}
Hardware is 88 B300 GPUs (11 nodes $\times$ 8) with fully sharded data parallel and a ZeRO-2-style schedule \cite{rajbhandari2020zero}. Each step draws 128 windows per GPU (64 open video, 64 robot), 11,264 in total. We run 20,000 steps: 225.3 million windows, of which 112.6 million are robot windows. The optimizer is AdamW \cite{loshchilov2019adamw} with peak learning rate $2\times10^{-4}$ for backbone and heads and gradient clipping at 1.0, a linear warmup over 1,000 steps, constant to step 16,000, and a linear cooldown to zero. The loss is the token-normalized joint flow matching of Eqs.~\eqref{eq:noise} and~\eqref{eq:loss} with $\lambda=50$; open-video windows carry zero state and no action loss. Instructions are dropped for 10\% of windows. The video autoencoder, text encoder, and unused image and audio streams stay frozen; the model is initialized from the native weights of an open video diffusion model, with new action and state projections and zero-initialized output layers. A step takes 6.0\,s at the median, the run costs 2,933 GPU-hours, and peak memory is 119.6\,GB per GPU.

\subsection{Training dynamics}
\begin{figure}[!t]
\centering
\includegraphics[width=\textwidth]{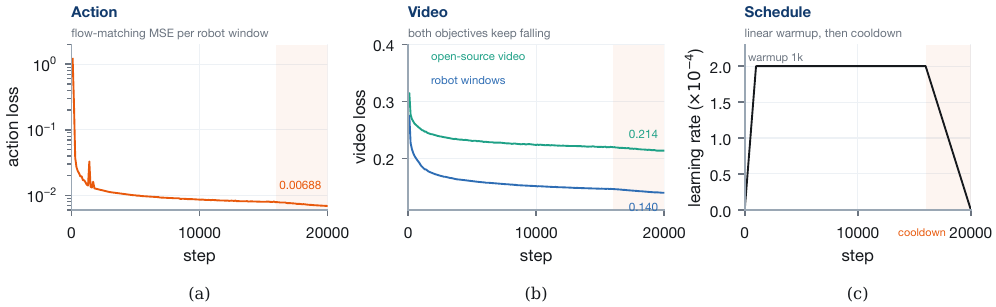}
\caption{\textbf{Final-run curves.} Every value averages all windows of a source in a step across all ranks; the shaded band marks the cooldown (steps 16,000--20,000). Relative and absolute action targets have different scales, so these curves are not comparable with V2 and V3. Co-training does not trade one objective for the other: both video losses fall throughout, and the action loss keeps falling into the cooldown.}
\label{fig:curves}
\end{figure}

Figure~\ref{fig:curves} tracks the three losses of the final run, aggregated over all 88 ranks. Robot action loss falls by more than two orders of magnitude, from 1.30 to 0.00688. Robot video loss falls from 0.323 to 0.140 and open-video loss from 0.355 to 0.214, so co-training stalls neither objective. The absence of competition is consistent with the near-orthogonal gradients of Section~\ref{sec:problem}: the two losses occupy different directions in the same parameters.

\begin{figure}[!t]
\centering
\includegraphics[width=\textwidth]{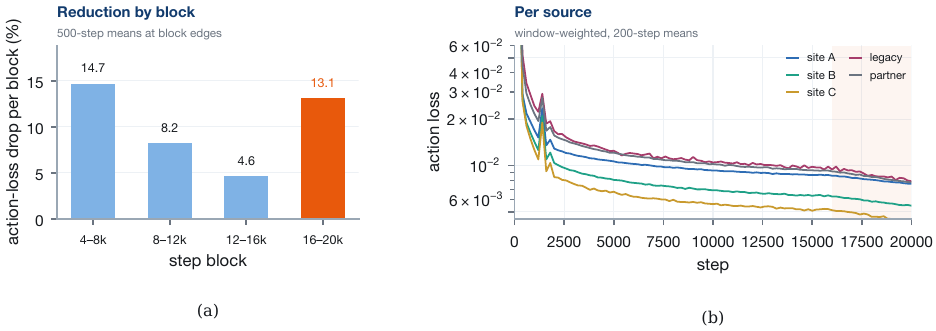}
\caption{\textbf{Where the action loss goes.} (a) Reduction within each 4,000-step block after warmup, from 500-step means centred on the block edges; the cooldown block removes 13.1\%, 2.8 times the preceding one. (b) Action loss per robot data source, window-weighted, 200-step means. Sources are anonymized; the spread at the end is under $2\times$, so no site is starving.}
\label{fig:cooldown}
\end{figure}

The cooldown is not cosmetic. Measured on 500-step means, the last 4,000 steps remove 13.1\% of the remaining action loss, 2.8 times the reduction of the preceding block. All five robot sources improve at a similar rate, and their final losses differ by less than a factor of two (Fig.~\ref{fig:cooldown}). A decay schedule that is shorter, or absent, leaves a measurable amount of action accuracy on the table; in our runs it was worth more than several thousand additional steps at constant learning rate.

\subsection{Early instability is an optimizer phenomenon}
\label{sec:spike}
\begin{figure}[!t]
\centering
\includegraphics[width=\textwidth]{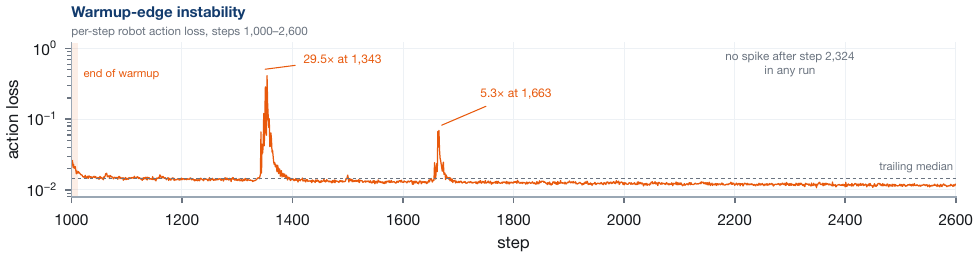}
\caption{\textbf{Warmup-edge instability.} Per-step robot action loss for steps 1,000--2,600 of the final run, log scale. Six spike episodes across three versions fall in a 1,000-step window at the end of warmup; none occurs afterwards. The spikes are an optimizer-state phenomenon, not a data phenomenon (Section~\ref{sec:spike}).}
\label{fig:spike}
\end{figure}

V3, V4 and V5 each showed short spikes in action loss: six episodes in total, all between steps 1,296 and 2,324. This is the end of warmup, when the learning rate first reaches its peak. All ranks and all data sources rose together, the share of the worst 1\% of windows fell, video loss barely moved, and recovery took tens of steps without intervention. No spike occurred after step 2,324 in any run. The largest reached $29.5\times$ the trailing median at step 1,343 and recovered within 20 steps; a second ($5.3\times$) followed at 1,663 (Fig.~\ref{fig:spike}). Logging every 10 steps, as is common, would have missed the peak.

Three tests exclude a data cause (Section~\ref{sec:spike}). In V3, two runs on identical data and identical $\tau$ disagreed: only one spiked. In V4, the exact spike batches were re-evaluated with fixed checkpoints on 8 GPUs, and their error was normal ($z\approx-0.7$). In V5, re-evaluating step-1,000 weights on the spike windows changed error by only $+0.1\%$. The optimizer state points to the mechanism. At the end of warmup, the per-parameter relative step size of the action output layer is about $35\times$ that of the backbone. A single update along the stored momentum makes the step-1,000 checkpoint's action error $2.39\times$ larger, against 8--12\% during stable training. The network sits near a stability edge at peak learning rate, and the action output layer is its most sensitive part --- unsurprising, since it is the only layer whose output is consumed by a controller rather than by a loss on latents.
\section{Training Infrastructure}
\label{sec:infra}

At this scale infrastructure decides what can be measured as much as what can be trained. Four components mattered; implementation detail is in Appendix~\ref{app:infra}.

\head{Stream while training.} When the first video run launched, only 44\% of the 25.75\,TB pool was on the training cluster's file system. Each node ran a puller shard that downloaded directly from object storage with pre-signed URLs, at an aggregate 435--600\,MB/s. Files were written under temporary names and renamed only after their size had been checked; a unit was marked ready only when all of its files had arrived, and the sampler refreshed the ready set every 20 seconds. Training launched with 11.2\,TB ready and pullers brought in the remaining 13.9\,TB in about 5.8 hours. Steps sampled only from units marked ready: there were zero read errors over the run, and the median data wait per step was 0.21\,ms. In other words, the run was never blocked, and nobody had to decide whether a partially copied corpus was safe to use.

\head{Per-window telemetry.} Every training window is logged with its step, rank, source, episode, centre frame, flow time, and its video and action loss. This record made the analyses in this paper possible: it showed that spikes hit all ranks at once, allowed spike batches to be rebuilt exactly for re-evaluation, and revealed that base-motion filtering duplicated about 7.8\% of windows in each step --- a bug in the sampler that no aggregate loss curve would have shown.

\head{Exact resumption.} Checkpoints store model and optimizer states, the RNG state of all 88 ranks and the data position, and resumption does not reseed. The final run was split into three jobs; in the overlap between two of them, all 716,800 window identities and flow times matched exactly. Metric uploads were moved off the training nodes after a network fault on the logging service crashed an earlier run: training nodes write local metrics, and a separate machine uploads them under the original run identity.

\begin{figure}[!t]
\centering
\includegraphics[width=\textwidth]{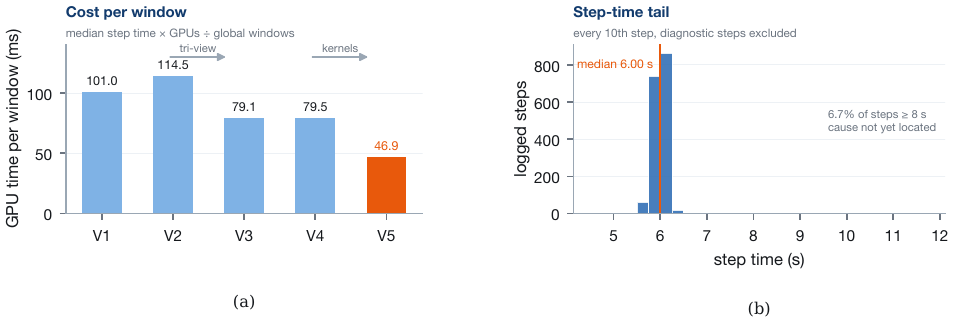}
\caption{\textbf{Throughput.} (a) GPU time per training window across versions: V2 used full activation recomputation, giving the lowest memory and the slowest steps; V1--V3 gains come mostly from tri-view tokenization and selective activation checkpointing, V4--V5 from the optimization bundle. (b) Step-time distribution of the final run; 6.7\% of logged steps took 8\,s or longer with short data waits, and their cause is not yet located.}
\label{fig:throughput}
\end{figure}

\head{Throughput.} Two changes account for most of the speed-up (Fig.~\ref{fig:throughput}). Tri-view tokenization reduced video tokens by 31\%. A bundle of 14 kernel and memory optimizations then cut the step time of the robot-relative run from 10.2\,s to 6.0\,s, or from 79.5 to 46.9\,ms per window per GPU. The bundle includes CUDA-graph capture of the autoencoder in 16-clip batches, trimming of unused history frames, batched neighbourhood attention and per-camera preprocessing, persistent attention kernels, a 160\,GiB pre-reserved memory pool, ZeRO-2-style sharding with parameters kept from forward to backward, and asynchronous step completion. The video-only V1 run reached 14.3\% model-FLOPs utilization for the transformer alone, a lower bound that excludes autoencoder encoding.

\section{Experiments}
\label{sec:exp}

\subsection{Protocols}
\head{Controlled layout and weight studies} run on four GPUs for 200 steps with two initializations and two seeds where stated, scoring held-out action loss and video PSNR. The 2+2 comparison uses a 498-episode subset and 25 rolled-out episodes. These studies are small by design: they decide between design options, not final quality.

\head{Open-loop prediction} uses the step-15,000 checkpoint, exported before cooldown, on held-out episodes. For each window, the predicted 32-step relative trajectory is composed with the measured pose at $t$ and compared with the measured future in the arm-base frame. Sampling uses 10 Euler steps with shift 5 and no guidance, settings chosen on 285 separate windows. Windows with base motion are skipped. Intervals come from 2,000 episode-level bootstrap resamples.

\head{Real-robot benchmark} post-trains each model on demonstrations of seven tasks and runs it autonomously on the physical robot: wiping a whiteboard, reorienting a bottle, multi-object sorting and selective fruit picking (purple grape, green grapes, one mangosteen, two mangosteens). A professional tester resets the scene to predefined start conditions (1 to 17 per task) and judges each trial; trials voided for operational reasons are excluded, and success rate is $\sum$ successes $/\,\sum$ valid trials. Most model--task cells have about 50 or more valid trials. Post-training is in joint space: new input and output layers map 24 state and 27 action channels, the backbone keeps its pretrained weights, targets are joint positions relative to the current measured state, and grippers and base velocity stay absolute. Training uses 8 GPUs, a global batch of 256 windows, peak learning rate $5\times10^{-5}$, 1,000-step warmup, and the epoch-10 checkpoint. Task data ranges from 1.2 to 5.7 hours of valid footage; the four fruit tasks share one model. Every baseline was post-trained on the same task data for 10 epochs.

\subsection{Do the interfaces explain the outcome?}
Table~\ref{tab:interfaces} collects the three interface decisions and the measured consequence of each. The pattern is consistent: each decision pays in wall-clock or memory \emph{and} in held-out action error or robot success. There is no trade to negotiate.

\begin{table}[!t]
\caption{Interface decisions and their measured consequences. All comparisons are controlled; success-rate deltas are on the real-robot benchmark with identical post-training data.}
\label{tab:interfaces}
\centering\footnotesize
\setlength{\tabcolsep}{3pt}
\begin{tabular}{@{}>{\raggedright\arraybackslash}p{0.215\textwidth}>{\raggedright\arraybackslash}p{0.335\textwidth}>{\raggedright\arraybackslash}p{0.345\textwidth}@{}}
\toprule
Decision & Mechanism & Measured effect \\
\midrule
Tri-view tokenization & one VAE pass per camera, width concat, camera index & $-21\%$ step time, $-19.9$\,GB per GPU, lower action error; $+23.0$ points success \\
2+2 window & 4 latents/view over 1.6\,s; 17 states and 32 actions at 30\,Hz & $1.79\times$ throughput, $-47\%$ memory, $-24\%$ rollout error; noising state costs $2.30\times$ \\
Relative measured targets & flange-relative pose on the measured trajectory & removes a 2.1-frame source-dependent lead; halves target span \\
\bottomrule
\end{tabular}
\end{table}

Weighting is one place where more is not better. The $\lambda$ sweep plateaus at 50; above it, the action term grows while video quality decays, and the action error does not improve. Because the 2+2 window's token count raises the effective action weight about fourfold relative to a standard video window, a $\lambda$ tuned for the latter is silently too large here. We report the plateau rather than a single number because the plateau is what transfers: it marks the point where the action gradient has saturated the capacity that the shared trunk can give it.

\subsection{Open-loop prediction}
\label{sec:openloop}
\begin{figure}[!t]
\centering
\includegraphics[width=\textwidth]{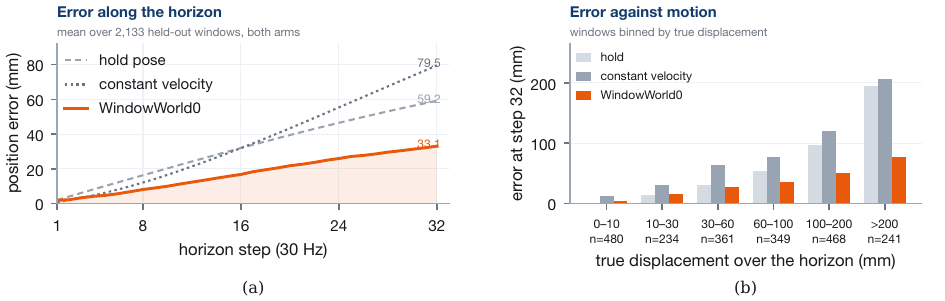}
\caption{\textbf{Open-loop accuracy.} (a) Position error along the horizon, mean over 2,133 held-out windows and both arms. (b) Error at step 32 for windows binned by true displacement; the advantage over hold grows with motion, reaching 39\% of hold above 200\,mm. For nearly static windows the model drifts about 5\,mm while hold is nearly exact, the main known weakness.}
\label{fig:openloop}
\end{figure}

Figure~\ref{fig:openloop} reports error along the horizon on 2,133 held-out windows. Over 32 steps the mean position error is 17.5\,mm, against 32.2\,mm for holding the pose and 35.7\,mm for constant velocity. At step 32 the values are 33.1, 59.2 and 79.5\,mm; the error grows sub-linearly, which is what a model of the task rather than of the last motion looks like. Rotation error is $3.80^\circ$ against $5.99^\circ$ for hold, and gripper error 4.05\% against 7.09\%; the model beats hold on 63.1\% of windows.

The structure of the error is more informative than its average. Binned by true displacement (Fig.~\ref{fig:openloop}b), the advantage grows with motion: above 200\,mm the model's error is 76.8\,mm against 195.7\,mm for hold, 39\%. Below 10\,mm it drifts 5.2\,mm while hold errs 0.58\,mm. A displacement-field parameterization (Section~\ref{sec:frame}) has no explicit notion of standing still; the zero action is the identity, but nothing in the loss prefers it, and terminal windows from edge padding are only a partial prior. This is the clearest remaining gap between the model and the controller it feeds.

On one production site, where \flow\ with 2,100 hours of in-domain pretraining had trained on all available data, \ww's held-out error is 4.2\,mm lower (95\% CI 2.8--5.7\,mm) and lower on 24 of 25 task $\times$ split groups. The models are scored against their own training targets, measured and commanded respectively, so this comparison is indicative rather than exact: part of the difference is the target parameterization, which is precisely the point of Section~\ref{sec:frame}.

\subsection{Real-robot benchmark}
\begin{figure}[!t]
\centering
\includegraphics[width=\textwidth]{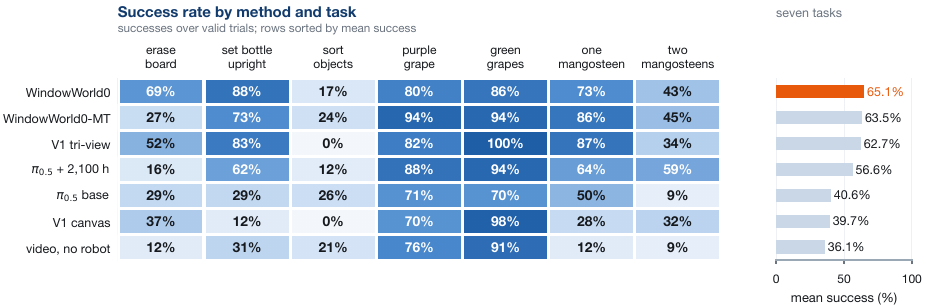}
\caption{\textbf{Success rate by method and task.} Successes over valid trials, colour and bold number give the rate; rows sorted by mean. The video backbone without robot pretraining, and V1 canvas, sit near 40\%; the same V1 checkpoint with tri-view reaches 62.7\%; robot pretraining on top of tri-view adds 2.4 points and changes the task profile. Every method stays at or below 26\% on sorting.}
\label{fig:bench}
\end{figure}

\begin{figure}[!t]
\centering
\includegraphics[width=\textwidth]{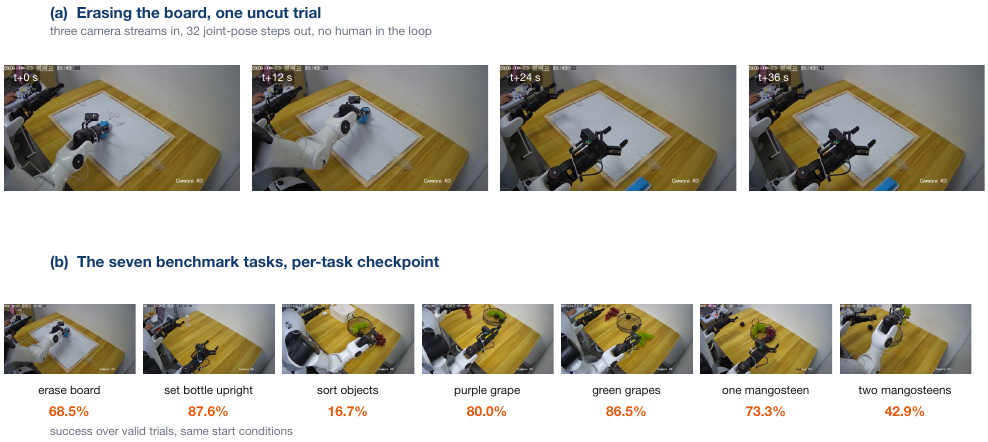}
\caption{\textbf{The robot and the seven tasks.} (a) One uncut successful trial of erasing the board, frames at 12\,s spacing, 2$\times$ speed. (b) One frame per task for the per-task \ww\ checkpoint; percentages are successes over valid trials from Fig.~\ref{fig:bench}. All trials run autonomously after the tester sets the start condition.}
\label{fig:robot}
\end{figure}

Figure~\ref{fig:bench} gives the full matrix. With per-task post-training \ww\ averages 65.1\% and outperforms the strongest baseline on four of seven tasks. \flow\ with in-domain pretraining averages 56.6\% and the public \flow\ base 40.6\%. Figure~\ref{fig:robot} shows one uncut successful trial per task.

\head{One model for seven tasks} The single multi-task checkpoint \ww-MT reaches 63.5\%, so one model covers all seven tasks at a cost of 1.6 points. The loss is uneven: it is weaker on erasing (26.8\% vs 68.5\%) and bottle reorientation (73.3\% vs 87.6\%) and stronger on all four fruit tasks and on sorting. The two tasks it loses are the two with the longest continuous motion and the most scene variation; the four fruit tasks share a tabletop layout and a single grasp vocabulary. Multi-task capacity is therefore not the binding constraint --- task interference in the visual prior is.

\head{What the video backbone already knows} The same video backbone without robot pretraining reaches 36.1\%, and video-only pretraining with the canvas layout (V1, 39.7\%) barely improves on it. The same V1 checkpoint post-trained with tri-view tokenization reaches 62.7\%, the largest single difference we measured. Two conclusions follow. First, most of what a video prior contributes is accessible only through a tokenization that respects the camera set; a canvas wastes it. Second, the 23-point gap is larger than any difference produced by robot pretraining in this study, so claims that a model is ``pretrained on video'' say little without the interface.

\head{What robot pretraining adds} Robot pretraining with the final recipe (V5 against V1, both tri-view) adds 2.4 points on average, with mixed signs: large on erasing ($+16$) and sorting, where V1 succeeded in 0 of 36 trials, and negative on green grapes and on one mangosteen ($-13.5$ each). The two grape tasks are near ceiling for the video-only model and near ceiling in absolute terms, so the negative deltas are partly a small-sample effect; the sorting result is not, and it is the task where the action prior matters most because the scene is cluttered and the correct next object is ambiguous from vision alone.

\begin{figure}[!t]
\centering
\includegraphics[width=\textwidth]{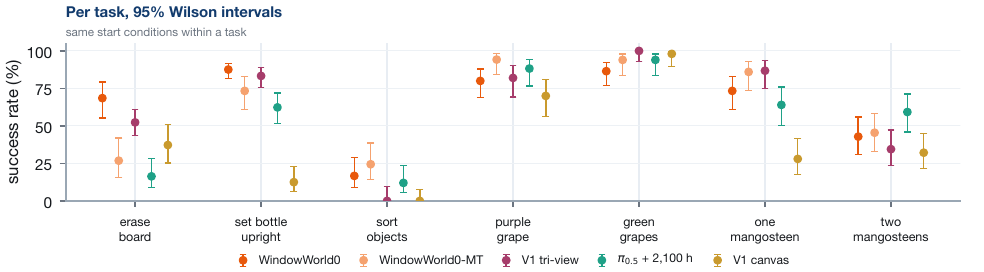}
\caption{\textbf{Per-task success with 95\% Wilson intervals.} Near 50\% with about 50 trials per cell, an interval spans roughly $\pm13$ points, so single-task differences of a few points are not resolvable. \ww\ is clearly ahead of the strongest external baseline on erasing and bottle reorientation, where the intervals do not overlap, and behind on the two grape tasks and on one mangosteen.}
\label{fig:pertask}
\end{figure}

\begin{figure}[!t]
\centering
\includegraphics[width=\textwidth]{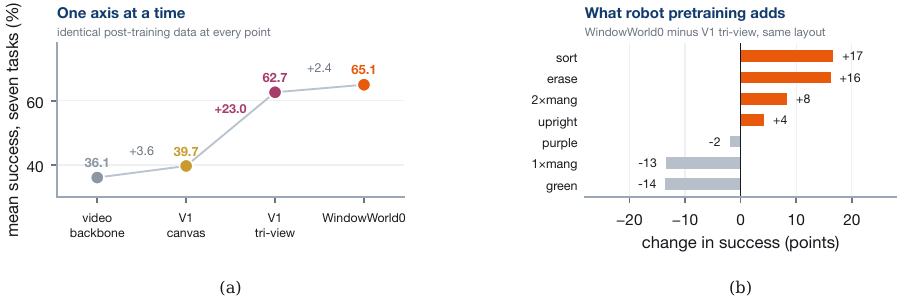}
\caption{\textbf{Where the gains come from.} (a) Mean success along one axis of change at a time, all with the same post-training data: video backbone, canvas layout, tri-view layout, then robot pretraining. The layout step is the largest. (b) Per-task change from V1 tri-view to \ww; robot pretraining buys erasing and sorting and costs points on two fruit tasks that are already near ceiling.}
\label{fig:transfer}
\end{figure}

\head{Caveats} With about 50 trials per cell, a 95\% interval \cite{wilson1927} spans roughly $\pm13$ points near 50\%. Several tasks have more than one version of the start-condition set, and not every method was evaluated on the same version, so cross-method differences on those tasks include a protocol component. The in-domain \flow\ sorting result comes from an earlier checkpoint of the same recipe. Benchmark snapshot: 2026-11-03.

\section{Limitations}
\label{sec:limits}

\head{Static drift} When the arm should stay still, predictions drift by about 5\,mm over 32 steps. Candidate causes are the share of terminal windows introduced by edge padding, the flow-time distribution and the number of sampling steps. A stationarity prior --- a small penalty on nonzero predicted displacement when the measured history is static, or a terminal-frame auxiliary loss --- is the obvious next intervention.

\head{Open-loop evaluation preceded the final checkpoint} Open-loop numbers are for step 15,000, not 20,000; the real-robot benchmark uses the final pretrained checkpoint after post-training. The cooldown removes 13.1\% of the remaining action loss, so the reported open-loop error is conservative.

\head{Warmup-edge instability} The spikes recover on their own but show that the action output layer sits close to its stability limit. Separate clipping or a lower learning rate for that layer, and a longer warmup, are the interventions that would confirm the mechanism; they have not been run at full scale.

\head{Benchmark statistics} Sample sizes per cell are modest, and start-condition sets differ between some evaluations. A shared, frozen protocol across all methods is in progress. Until then, per-task intervals, not means, are the honest summary.

\head{Long-horizon composition} Every method scores 26\% or less on multi-object sorting, which needs several grasps and object classification. This is not a perception failure --- the objects are recognized --- but a failure of task progress: the model has no representation of what remains to be done. More long-horizon data and an explicit progress variable are the next step, and we expect them to matter more than additional video.

\section{Conclusion}
Across five versions, the video objective helped action learning most when the interface between the two was designed carefully. That interface has three parts: how cameras become tokens, how much time a window contains, and which signal the actions are compared against. With these three in place, a 1:1 mixture of public video and robot data trains stably for 20,000 steps, and the resulting model reaches a higher mean success rate than an action model pretrained on 2,100 hours of data from the same robot, although per-task intervals often overlap. The two objectives cooperate through a shared sequence, not through a shared gradient: their gradients are nearly orthogonal, and the weight that balances them is best set at the plateau of action error.

Two negative results seem as useful as the positive ones. A video prior without an appropriate tokenization is worth little on a multi-camera robot --- 39.7\% against 62.7\% for the same weights. And in-domain robot pretraining, the expensive ingredient, adds a modest and uneven 2.4 points at fixed interface. If the goal is a robot foundation model that generalizes across scenes, the interface is the lever; if the goal is a specific skill, the data is. Most real deployments need both, and knowing which is which is the practical content of this report.

\bibliographystyle{unsrtnat}
\bibliography{references}

\appendix

\section{Version configurations}
\label{app:versions}
Table~\ref{tab:versions} lists the configurations of the five full-scale runs. V3 was stopped early to free GPUs for V4, and V4 was stopped early at step 9,050. Robot action losses for absolute (V2, V3) and relative (V4, V5) targets are on different scales. In co-training runs, logged action loss is diluted by video-only windows and is reported per robot window.

\begin{table}[H]
\caption{Configurations of the five full-scale versions. ``Spike episodes'' counts transient action-loss spikes; V2's were not tracked.}
\label{tab:versions}
\centering
\resizebox{\textwidth}{!}{%
\begin{tabular}{@{}lccccc@{}}
\toprule
 & V1 & V2 & V3 & V4 & V5 \\
\midrule
Initialization & native & V1 backbone & native & native & native \\
GPUs $\times$ windows/GPU & $88\times128$ & $64\times128$ & $88\times(64{+}64)$ & $88\times128$ & $88\times(64{+}64)$ \\
Data & video & robot & video + robot & robot & video + robot \\
Camera layout & canvas & canvas & tri-view & tri-view & tri-view \\
Action & --- & absolute (25-D) & absolute, commanded (20-D) & relative, measured (20-D) & relative, measured (20-D) \\
$\lambda$ & --- & 10 & 50 & 50 & 50 \\
LR backbone / heads & $2\mathrm{e}{-4}$ / --- & $2\mathrm{e}{-5}$ / $1\mathrm{e}{-4}$ & $2\mathrm{e}{-4}$ / $1\mathrm{e}{-3}$ & $2\mathrm{e}{-4}$ / $2\mathrm{e}{-4}$ & $2\mathrm{e}{-4}$ / $2\mathrm{e}{-4}$ \\
Edge padding & --- & no & no & no & yes \\
Steps completed & 20,000 & $\geq$10,420 & 4,210 & 9,050 & 20,000 \\
s/step $\cdot$ ms/window & 12.93 $\cdot$ 101.0 & 14.65 $\cdot$ 114.5 & 10.12 $\cdot$ 79.1 & 10.17 $\cdot$ 79.5 & 6.00 $\cdot$ 46.9 \\
Spike episodes & none & not tracked & 3 & 1 & 2 \\
\bottomrule
\end{tabular}}
\end{table}

\section{Open-video corpora}
\label{app:data}
Table~\ref{tab:corpora} lists the 31 corpora with planned share of windows, episodes selected under the storage budget, size in TB, and final video loss in the video-only run. Sources are sampled in proportion to the square root of legal centre frames; realized shares matched plan to within 0.035 percentage points.

\begin{table*}[!t]
\caption{The 31 open-source video corpora. Share is the planned percentage of open-video windows; episodes are those selected under the 25.75\,TB budget; loss is the final video loss after the video-only run of 20,000 steps. Totals: 281,524 episodes, 25.75\,TB.}
\label{tab:corpora}
\centering\footnotesize
\begin{tabular}{@{}rlrrrr@{}}
\toprule
\# & Corpus & Share (\%) & Episodes & TB & Video loss \\
\midrule
1 & Eidon & 12.777 & 10,301 & 1.119 & 0.2383 \\
2 & Gen-HumanEgo & 12.595 & 16,367 & 6.333 & 0.1338 \\
3 & Open-AOE & 11.201 & 12,794 & 3.130 & 0.1469 \\
4 & Xperience-10M & 9.370 & 9,846 & 3.051 & 0.1618 \\
5 & Stereo-550 & 9.289 & 1,392 & 0.840 & 0.2016 \\
6 & ABC-130K & 9.251 & 23,314 & 1.882 & 0.1313 \\
7 & RealOmni & 9.050 & 36,157 & 3.174 & 0.0751 \\
8 & MolmoAct2 & 3.748 & 9,797 & 0.723 & 0.1355 \\
9 & DROID & 3.186 & 71,586 & 0.870 & 0.0848 \\
10 & AgiBot World & 2.485 & 8,668 & 0.458 & 0.0738 \\
11 & PrimeBot & 2.454 & 8,630 & 0.697 & 0.1457 \\
12 & RW-RL & 2.312 & 7,273 & 0.268 & 0.1377 \\
13 & HIW500 & 2.121 & 7,428 & 0.674 & 0.2348 \\
14 & RealSource & 1.622 & 7,002 & 0.357 & 0.0711 \\
15 & Assembly101 & 1.421 & 350 & 0.200 & 0.1754 \\
16 & Galaxea & 1.357 & 5,869 & 0.574 & 0.1021 \\
17 & EgoSuite & 1.075 & 1,946 & 0.210 & 0.1791 \\
18 & HiFi-UMI & 0.980 & 16,455 & 0.264 & 0.1353 \\
19 & T-Rex & 0.904 & 5,463 & 0.390 & 0.0567 \\
20 & Stera-10M & 0.777 & 296 & 0.210 & 0.1951 \\
21 & RW-RL-HIL & 0.558 & 2,374 & 0.156 & 0.0628 \\
22 & EPIC-Kitchens & 0.427 & 268 & 0.010 & 0.2183 \\
23 & EgoSteer & 0.302 & 4,985 & 0.051 & 0.0409 \\
24 & RoboMIND & 0.227 & 5,153 & 0.030 & 0.0735 \\
25 & GR1 & 0.145 & 2,896 & 0.025 & 0.0783 \\
26 & PalmDex & 0.135 & 1,376 & 0.022 & 0.1326 \\
27 & DexWild & 0.117 & 2,036 & 0.007 & 0.1692 \\
28 & ICL & 0.091 & 831 & 0.020 & 0.0762 \\
29 & RoboMIND 2.0 & 0.021 & 238 & 0.004 & 0.1037 \\
30 & RoboSet & 0.002 & 426 & 0.001 & 0.1197 \\
31 & HumanPlus & 0.001 & 7 & 0.001 & 0.2477 \\
\midrule
\multicolumn{2}{@{}l}{Total} & 100.000 & 281,524 & 25.75 & \\
\bottomrule
\end{tabular}
\end{table*}

\section{Benchmark cells}
\label{app:bench}
Table~\ref{tab:cells} gives successes over valid trials for every method and task in Fig.~\ref{fig:bench}, with Wilson 95\% intervals for the per-task \ww\ row.

\begin{table*}[!t]
\caption{Successes over valid trials for every method and task, with per-task rate in percent and the unweighted mean over seven tasks. Benchmark snapshot 2026-11-03. Trials voided for operational reasons are excluded.}
\label{tab:cells}
\centering\footnotesize
\setlength{\tabcolsep}{3pt}
\begin{tabular}{@{}lcccccccc@{}}
\toprule
Method & erase & upright & sort & purple & green & 1 mang & 2 mang & Mean \\
\midrule
WindowWorld0 & 68.5 (37/54) & 87.6 (148/169) & 16.7 (9/54) & 80.0 (52/65) & 86.5 (64/74) & 73.3 (44/60) & 42.9 (24/56) & 65.1 \\
WindowWorld0-MT & 26.8 (11/41) & 73.3 (44/60) & 24.4 (11/45) & 94.2 (49/52) & 94.0 (47/50) & 86.0 (43/50) & 45.5 (25/55) & 63.5 \\
V1 tri-view & 52.3 (67/128) & 83.3 (95/114) & 0.0 (0/36) & 82.0 (41/50) & 100.0 (50/50) & 86.8 (46/53) & 34.5 (20/58) & 62.7 \\
$\pi_{0.5}$+2,100 h & 16.4 (9/55) & 62.4 (53/85) & 12.0 (6/50) & 88.2 (45/51) & 94.0 (47/50) & 64.0 (32/50) & 59.3 (32/54) & 56.6 \\
$\pi_{0.5}$ base & 29.1 (16/55) & 29.4 (15/51) & 26.0 (13/50) & 70.6 (36/51) & 70.0 (35/50) & 50.0 (35/70) & 9.1 (5/55) & 40.6 \\
V1 canvas & 37.3 (19/51) & 12.5 (8/64) & 0.0 (0/46) & 70.0 (35/50) & 98.0 (50/51) & 28.0 (14/50) & 32.1 (18/56) & 39.7 \\
video, no robot & 12.5 (6/48) & 31.1 (28/90) & 20.8 (10/48) & 76.5 (39/51) & 90.7 (49/54) & 12.3 (9/73) & 8.6 (5/58) & 36.1 \\
\bottomrule
\end{tabular}
\end{table*}

\section{Implementation notes}
\label{app:infra}
\head{VAE and text encoder} Both are frozen throughout. The autoencoder accepts clips of at least nine frames; a 2+2 window pads each four-frame segment to nine and keeps the required latents, verified by per-frame perturbation tests. Encoding is captured in CUDA graphs at a batch of 16 clips, which removes launch overhead that dominated short sequences.

\head{Attention and memory} Batched neighbourhood attention is used within a camera and full attention across the sequence; per-camera preprocessing is fused into one kernel. A 160\,GiB memory pool is pre-reserved at start-up to avoid fragmentation over 20,000 steps. Parameters are kept resident from forward to backward under a ZeRO-2-style shard, with asynchronous step completion so that the next batch is prepared while gradients are reduced.

\head{Reproducibility} Every window's identity is a tuple of (source, episode, centre frame, flow time). Checkpoints contain model, optimizer, all 88 RNG states and the data position, and resumption does not reseed. The final run spans three jobs; over the overlap, 716,800 identities and flow times matched exactly, which we treat as the definition of an exact resume.

\head{Instrumentation} Per-window losses are written locally on each training node and uploaded by a separate machine under the original run identity, so a logging-service fault cannot stop a run. This separation was introduced after a network fault on the logging service crashed an earlier job.

\section{Contributions}
\label{app:contrib}
Bingye Chen, Hao Dong$^{*}$, Hongfei Niu, Houlong Xiong, Naiting Zhong, Peisen Jia,
Qian Zhu$^{*}$, Ran Cheng$^{*}$, Travis Davies, Wenqun~Wang, Xiaoqi~Li, Xinyi Xie, Xiuxiu Zhang,
Yiyu Ren, Youchao~Zhang, Youzhang He, Zechen Wang, Zhenqi Qiu, Ziyang Liu.

\vspace{4pt}
{\footnotesize $^{*}$Project lead. Authors are listed in alphabetical order.}

\vspace{10pt}
{\small\textbf{Author contributions}\\[3pt]
\textbf{Model design and training:} Youchao Zhang, Xiuxiu Zhang, Qian Zhu, Bingye Chen, Zechen Wang, Houlong Xiong\\
\textbf{Data:} Houlong Xiong, Xiaoqi Li, Youchao Zhang, Bingye Chen, Zhenqi Qiu\\
\textbf{Training acceleration:} Bingye Chen\\
\textbf{Real-robot evaluation:} Wenqun Wang, Naiting Zhong\par}

\end{document}